\documentclass[a4paper,fleqn]{cas-dc}
\usepackage{tabularx}
\usepackage{xurl}
\ifdefined\pdfminorversion\pdfminorversion=7\fi
\ExplSyntaxOn
\cs_new:Npn \eswa_cite_value:nn #1#2
  {
    \cs_if_exist:cTF { eswa_cite_#1_#2: }
      { \use:c { eswa_cite_#1_#2: } }
      { \PackageError{eswa-citations}{Undefined~citation~key~#2}{} }
  }
\cs_new_protected:Npn \eswa_cite_join:n #1
  {
    \int_zero:N \l_tmpa_int
    \clist_map_inline:Nn \l_tmpa_clist
      {
        \int_incr:N \l_tmpa_int
        \int_compare:nNnT { \l_tmpa_int } > { 1 } { ; \c_space_tl }
        \eswa_cite_value:nn {#1} {##1}
      }
  }
\cs_new_protected:Npn \eswa_cite_sort:
  {
    \clist_sort:Nn \l_tmpa_clist
      {
        \int_compare:nNnTF
          { \eswa_cite_value:nn {rank} {##1} } >
          { \eswa_cite_value:nn {rank} {##2} }
          { \sort_return_swapped: }
          { \sort_return_same: }
      }
  }
\NewDocumentCommand \parencite { m }
  {
    \group_begin:
    \clist_set:Nn \l_tmpa_clist {#1}
    \clist_remove_duplicates:N \l_tmpa_clist
    \clist_sort:Nn \l_tmpa_clist
      {
        \str_compare:nNnTF {##1} > {##2}
          { \sort_return_swapped: }
          { \sort_return_same: }
      }
    \cs_if_exist:cTF { eswa_cite_cluster_\clist_use:Nn \l_tmpa_clist {,}: }
      { \use:c { eswa_cite_cluster_\clist_use:Nn \l_tmpa_clist {,}: } }
      { \eswa_cite_sort: ( \eswa_cite_join:n {parent} ) }
    \group_end:
  }
\NewDocumentCommand \textcite { m }
  {
    \group_begin:
    \clist_set:Nn \l_tmpa_clist {#1}
    \clist_remove_duplicates:N \l_tmpa_clist
    \eswa_cite_join:n {text}
    \group_end:
  }
\cs_new:cpn { eswa_cite_parent_data_cholecseg: } { Alabi,~2025 }
\cs_new:cpn { eswa_cite_text_data_cholecseg: } { Alabi~(2025) }
\cs_new:cpn { eswa_cite_rank_data_cholecseg: } { 1 }
\cs_new:cpn { eswa_cite_parent_r15: } { Alabi~et~al.,~2025 }
\cs_new:cpn { eswa_cite_text_r15: } { Alabi~et~al.~(2025) }
\cs_new:cpn { eswa_cite_rank_r15: } { 2 }
\cs_new:cpn { eswa_cite_parent_r05: } { Alabi~et~al.,~2026 }
\cs_new:cpn { eswa_cite_text_r05: } { Alabi~et~al.~(2026) }
\cs_new:cpn { eswa_cite_rank_r05: } { 3 }
\cs_new:cpn { eswa_cite_parent_r18: } { Bati\'{c}~et~al.,~2024 }
\cs_new:cpn { eswa_cite_text_r18: } { Bati\'{c}~et~al.~(2024) }
\cs_new:cpn { eswa_cite_rank_r18: } { 4 }
\cs_new:cpn { eswa_cite_parent_r07: } { Bouthillier~et~al.,~2021 }
\cs_new:cpn { eswa_cite_text_r07: } { Bouthillier~et~al.~(2021) }
\cs_new:cpn { eswa_cite_rank_r07: } { 5 }
\cs_new:cpn { eswa_cite_parent_r27: } { Carion~et~al.,~2020 }
\cs_new:cpn { eswa_cite_text_r27: } { Carion~et~al.~(2020) }
\cs_new:cpn { eswa_cite_rank_r27: } { 6 }
\cs_new:cpn { eswa_cite_parent_r10: } { Chen~et~al.,~2023 }
\cs_new:cpn { eswa_cite_text_r10: } { Chen~et~al.~(2023) }
\cs_new:cpn { eswa_cite_rank_r10: } { 7 }
\cs_new:cpn { eswa_cite_parent_r39: } { Chen~et~al.,~2026 }
\cs_new:cpn { eswa_cite_text_r39: } { Chen~et~al.~(2026) }
\cs_new:cpn { eswa_cite_rank_r39: } { 8 }
\cs_new:cpn { eswa_cite_parent_r16: } { Cheng~et~al.,~2022 }
\cs_new:cpn { eswa_cite_text_r16: } { Cheng~et~al.~(2022) }
\cs_new:cpn { eswa_cite_rank_r16: } { 9 }
\cs_new:cpn { eswa_cite_parent_r32: } { Deng~et~al.,~2009 }
\cs_new:cpn { eswa_cite_text_r32: } { Deng~et~al.~(2009) }
\cs_new:cpn { eswa_cite_rank_r32: } { 10 }
\cs_new:cpn { eswa_cite_parent_r30: } { Dietterich~et~al.,~1997 }
\cs_new:cpn { eswa_cite_text_r30: } { Dietterich~et~al.~(1997) }
\cs_new:cpn { eswa_cite_rank_r30: } { 11 }
\cs_new:cpn { eswa_cite_parent_r02: } { Gui~\&~Wang,~2024 }
\cs_new:cpn { eswa_cite_text_r02: } { Gui~and~Wang~(2024) }
\cs_new:cpn { eswa_cite_rank_r02: } { 12 }
\cs_new:cpn { eswa_cite_parent_r35: } { Jouppi~et~al.,~2020 }
\cs_new:cpn { eswa_cite_text_r35: } { Jouppi~et~al.~(2020) }
\cs_new:cpn { eswa_cite_rank_r35: } { 13 }
\cs_new:cpn { eswa_cite_parent_r25: } { K.~He~et~al.,~2016 }
\cs_new:cpn { eswa_cite_text_r25: } { K.~He~et~al.~(2016) }
\cs_new:cpn { eswa_cite_rank_r25: } { 14 }
\cs_new:cpn { eswa_cite_parent_r09: } { K.~He~et~al.,~2017 }
\cs_new:cpn { eswa_cite_text_r09: } { K.~He~et~al.~(2017) }
\cs_new:cpn { eswa_cite_rank_r09: } { 15 }
\cs_new:cpn { eswa_cite_parent_r28: } { Kirillov~et~al.,~2020 }
\cs_new:cpn { eswa_cite_text_r28: } { Kirillov~et~al.~(2020) }
\cs_new:cpn { eswa_cite_rank_r28: } { 16 }
\cs_new:cpn { eswa_cite_parent_r26: } { Kuhn,~1955 }
\cs_new:cpn { eswa_cite_text_r26: } { Kuhn~(1955) }
\cs_new:cpn { eswa_cite_rank_r26: } { 17 }
\cs_new:cpn { eswa_cite_parent_r12: } { Li~et~al.,~2026 }
\cs_new:cpn { eswa_cite_text_r12: } { Li~et~al.~(2026) }
\cs_new:cpn { eswa_cite_rank_r12: } { 18 }
\cs_new:cpn { eswa_cite_parent_r33: } { Loshchilov~\&~Hutter,~2019 }
\cs_new:cpn { eswa_cite_text_r33: } { Loshchilov~and~Hutter~(2019) }
\cs_new:cpn { eswa_cite_rank_r33: } { 19 }
\cs_new:cpn { eswa_cite_parent_r23: } { Maier-Hein~et~al.,~2024 }
\cs_new:cpn { eswa_cite_text_r23: } { Maier-Hein~et~al.~(2024) }
\cs_new:cpn { eswa_cite_rank_r23: } { 20 }
\cs_new:cpn { eswa_cite_parent_r29: } { Milletari~et~al.,~2016 }
\cs_new:cpn { eswa_cite_text_r29: } { Milletari~et~al.~(2016) }
\cs_new:cpn { eswa_cite_rank_r29: } { 21 }
\cs_new:cpn { eswa_cite_parent_r13: } { Nwoye~et~al.,~2020 }
\cs_new:cpn { eswa_cite_text_r13: } { Nwoye~et~al.~(2020) }
\cs_new:cpn { eswa_cite_rank_r13: } { 22 }
\cs_new:cpn { eswa_cite_parent_r01: } { Nwoye~et~al.,~2022 }
\cs_new:cpn { eswa_cite_text_r01: } { Nwoye~et~al.~(2022) }
\cs_new:cpn { eswa_cite_rank_r01: } { 23 }
\cs_new:cpn { eswa_cite_parent_r06: } { Nwoye,~Alapatt,~et~al.,~2023 }
\cs_new:cpn { eswa_cite_text_r06: } { Nwoye,~Alapatt,~et~al.~(2023) }
\cs_new:cpn { eswa_cite_rank_r06: } { 24 }
\cs_new:cpn { eswa_cite_parent_r03: } { Nwoye,~Yu,~et~al.,~2023 }
\cs_new:cpn { eswa_cite_text_r03: } { Nwoye,~Yu,~et~al.~(2023) }
\cs_new:cpn { eswa_cite_rank_r03: } { 25 }
\cs_new:cpn { eswa_cite_parent_r40: } { P.~Wang~et~al.,~2022 }
\cs_new:cpn { eswa_cite_text_r40: } { P.~Wang~et~al.~(2022) }
\cs_new:cpn { eswa_cite_rank_r40: } { 26 }
\cs_new:cpn { eswa_cite_parent_r37: } { Padilla~et~al.,~2021 }
\cs_new:cpn { eswa_cite_text_r37: } { Padilla~et~al.~(2021) }
\cs_new:cpn { eswa_cite_rank_r37: } { 27 }
\cs_new:cpn { eswa_cite_parent_r17: } { Pei~et~al.,~2025 }
\cs_new:cpn { eswa_cite_text_r17: } { Pei~et~al.~(2025) }
\cs_new:cpn { eswa_cite_rank_r17: } { 28 }
\cs_new:cpn { eswa_cite_parent_r22: } { Pham~et~al.,~2017 }
\cs_new:cpn { eswa_cite_text_r22: } { Pham~et~al.~(2017) }
\cs_new:cpn { eswa_cite_rank_r22: } { 29 }
\cs_new:cpn { eswa_cite_parent_data_cholec50: } { Research~Group~CAMMA,~2023 }
\cs_new:cpn { eswa_cite_text_data_cholec50: } { Research~Group~CAMMA~(2023) }
\cs_new:cpn { eswa_cite_rank_data_cholec50: } { 30 }
\cs_new:cpn { eswa_cite_parent_r38: } { Rueckert~et~al.,~2026 }
\cs_new:cpn { eswa_cite_text_r38: } { Rueckert~et~al.~(2026) }
\cs_new:cpn { eswa_cite_rank_r38: } { 31 }
\cs_new:cpn { eswa_cite_parent_r19: } { Sharma~et~al.,~2023 }
\cs_new:cpn { eswa_cite_text_r19: } { Sharma~et~al.~(2023) }
\cs_new:cpn { eswa_cite_rank_r19: } { 32 }
\cs_new:cpn { eswa_cite_parent_r04: } { Shin~et~al.,~2026 }
\cs_new:cpn { eswa_cite_text_r04: } { Shin~et~al.~(2026) }
\cs_new:cpn { eswa_cite_rank_r04: } { 33 }
\cs_new:cpn { eswa_cite_parent_r34: } { T.~He~et~al.,~2019 }
\cs_new:cpn { eswa_cite_text_r34: } { T.~He~et~al.~(2019) }
\cs_new:cpn { eswa_cite_rank_r34: } { 34 }
\cs_new:cpn { eswa_cite_parent_r08: } { T.-Y.~Lin~et~al.,~2014 }
\cs_new:cpn { eswa_cite_text_r08: } { T.-Y.~Lin~et~al.~(2014) }
\cs_new:cpn { eswa_cite_rank_r08: } { 35 }
\cs_new:cpn { eswa_cite_parent_r24: } { Tejani~et~al.,~2024 }
\cs_new:cpn { eswa_cite_text_r24: } { Tejani~et~al.~(2024) }
\cs_new:cpn { eswa_cite_rank_r24: } { 36 }
\cs_new:cpn { eswa_cite_parent_r31: } { Viola~et~al.,~2005 }
\cs_new:cpn { eswa_cite_text_r31: } { Viola~et~al.~(2005) }
\cs_new:cpn { eswa_cite_rank_r31: } { 37 }
\cs_new:cpn { eswa_cite_parent_r14: } { W.~Lin~et~al.,~2024 }
\cs_new:cpn { eswa_cite_text_r14: } { W.~Lin~et~al.~(2024) }
\cs_new:cpn { eswa_cite_rank_r14: } { 38 }
\cs_new:cpn { eswa_cite_parent_r41: } { Wagner~et~al.,~2023 }
\cs_new:cpn { eswa_cite_text_r41: } { Wagner~et~al.~(2023) }
\cs_new:cpn { eswa_cite_rank_r41: } { 39 }
\cs_new:cpn { eswa_cite_parent_r36: } { X.~Wang~et~al.,~2020 }
\cs_new:cpn { eswa_cite_text_r36: } { X.~Wang~et~al.~(2020) }
\cs_new:cpn { eswa_cite_rank_r36: } { 40 }
\cs_new:cpn { eswa_cite_parent_r21: } { Zhou~et~al.,~2012 }
\cs_new:cpn { eswa_cite_text_r21: } { Zhou~et~al.~(2012) }
\cs_new:cpn { eswa_cite_rank_r21: } { 41 }
\cs_new:cpn { eswa_cite_parent_r20: } { Zhu~et~al.,~2021 }
\cs_new:cpn { eswa_cite_text_r20: } { Zhu~et~al.~(2021) }
\cs_new:cpn { eswa_cite_rank_r20: } { 42 }
\cs_new:cpn { eswa_cite_parent_r11: } { Zou~et~al.,~2025 }
\cs_new:cpn { eswa_cite_text_r11: } { Zou~et~al.~(2025) }
\cs_new:cpn { eswa_cite_rank_r11: } { 43 }

\cs_new:cpn { eswa_cite_cluster_data_cholec50,data_cholecseg: } { (Alabi,~2025;~Research~Group~CAMMA,~2023) }
\cs_new:cpn { eswa_cite_cluster_data_cholec50,data_cholecseg,r01,r05: } { (Alabi,~2025;~Alabi~et~al.,~2026;~Nwoye~et~al.,~2022;~Research~Group~CAMMA,~2023) }
\cs_new:cpn { eswa_cite_cluster_data_cholec50,r01: } { (Nwoye~et~al.,~2022;~Research~Group~CAMMA,~2023) }
\cs_new:cpn { eswa_cite_cluster_data_cholec50,r01,r03,r06: } { (Nwoye~et~al.,~2022;~Nwoye,~Yu,~et~al.,~2023;~Nwoye,~Alapatt,~et~al.,~2023;~Research~Group~CAMMA,~2023) }
\cs_new:cpn { eswa_cite_cluster_data_cholec50,r01,r06: } { (Nwoye~et~al.,~2022;~Nwoye,~Alapatt,~et~al.,~2023;~Research~Group~CAMMA,~2023) }
\cs_new:cpn { eswa_cite_cluster_data_cholecseg,r05: } { (Alabi,~2025;~Alabi~et~al.,~2026) }
\cs_new:cpn { eswa_cite_cluster_r01,r02: } { (Gui~\&~Wang,~2024;~Nwoye~et~al.,~2022) }
\cs_new:cpn { eswa_cite_cluster_r01,r06: } { (Nwoye~et~al.,~2022;~Nwoye,~Alapatt,~et~al.,~2023) }
\cs_new:cpn { eswa_cite_cluster_r03,r04: } { (Nwoye,~Yu,~et~al.,~2023;~Shin~et~al.,~2026) }
\cs_new:cpn { eswa_cite_cluster_r03,r06: } { (Nwoye,~Yu,~et~al.,~2023;~Nwoye,~Alapatt,~et~al.,~2023) }
\cs_new:cpn { eswa_cite_cluster_r08,r09: } { (K.~He~et~al.,~2017;~T.-Y.~Lin~et~al.,~2014) }
\cs_new:cpn { eswa_cite_cluster_r08,r37: } { (T.-Y.~Lin~et~al.,~2014;~Padilla~et~al.,~2021) }
\cs_new:cpn { eswa_cite_cluster_r10,r11,r12: } { (Chen~et~al.,~2023;~Li~et~al.,~2026;~Zou~et~al.,~2025) }
\cs_new:cpn { eswa_cite_cluster_r16,r28,r29: } { (Cheng~et~al.,~2022;~Kirillov~et~al.,~2020;~Milletari~et~al.,~2016) }
\cs_new:cpn { eswa_cite_cluster_r21,r22: } { (Pham~et~al.,~2017;~Zhou~et~al.,~2012) }
\cs_new:cpn { eswa_cite_cluster_r26,r27: } { (Carion~et~al.,~2020;~Kuhn,~1955) }
\cs_new:cpn { eswa_cite_cluster_r38,r39: } { (Chen~et~al.,~2026;~Rueckert~et~al.,~2026) }
\cs_new:cpn { eswa_cite_cluster_r38,r41: } { (Rueckert~et~al.,~2026;~Wagner~et~al.,~2023) }
\ExplSyntaxOff

\shorttitle{Frame-level training and instrument-level action attribution}
\shortauthors{Yanchong Xue et al.}
\hypersetup{pdfauthor={Yanchong Xue, Wanting Zhang, Lingtao Yu, Guochao Zhang},pdfcreator={LaTeX and Elsevier CAS}}
\begin{document}
\ifdefined\XeTeXversion\fi
\title[mode=title]{Surgical action triplet segmentation with additional frame-labeled training images: A paired evaluation of detection and instrument-level action attribution}
\author[1]{Yanchong Xue}[orcid=0009-0000-2834-994X]
\ead{thouofsgs@hrbeu.edu.cn}
\author[1]{Wanting Zhang}[orcid=0009-0001-9495-0263]
\ead{zhangwt@hrbeu.edu.cn}
\author[1]{Lingtao Yu}[orcid=0009-0004-9745-6211]
\cormark[1]
\ead{yulingtaohrbeu@163.com}
\author[2]{Guochao Zhang}[orcid=0009-0002-2625-6306]
\ead{m18689856730@163.com}
\affiliation[1]{organization={College of Mechanical and Electrical Engineering, Harbin Engineering University},
  addressline={No. 145 Nantong Street, Nangang District},
  city={Harbin}, postcode={150001}, state={Heilongjiang Province}, country={P. R. China}}
\affiliation[2]{organization={Department of Thoracic Surgery I, Hainan Cancer Hospital},
  addressline={No. 6 Changbin West 4th Street, Xiuying District},
  city={Haikou}, postcode={570312}, state={Hainan Province}, country={P. R. China}}
\cortext[1]{Corresponding author.}
\begin{abstract}
When two laparoscopic graspers retract different organs, frame-level labels record both instrument--verb--target triplets. We tested whether adding frame-labeled images improves detection and helps assign each action to the correct instrument mask. Within each pair, both runs started from identical weights and followed the same update schedule on 15,327 instance-annotated CholecTriplet-Seg frames. One run also sampled from 41,829 frame-labeled CholecT50 images, pooling triplet scores across candidate instruments. On eight test cholecystectomies, pooled average precision (AP) for joint mask and triplet detection rose by 2.96 and 2.65 points for two fine-tuning seeds of the target-conditioned competition network (TarCoNet) and by 1.63 points for Mask2Former-Triplet. Most of each gain came from triplets already represented in the instance annotations. In 639 frames where instruments of the same type had different triplets, all three comparisons yielded higher AP. Two also yielded more correct assignments. For the second TarCoNet seed, AP rose by 3.18 points while correct assignments fell from 694 to 660 among the 1,642 annotated instrument instances. For systems that report one action per instrument, we recommend pairing detection AP with the fraction of annotated instruments matched to a mask carrying the correct top-ranked triplet.
\end{abstract}
\maketitle
\hypersetup{pdftitle={Surgical action triplet segmentation with additional frame-labeled training images: A paired evaluation of detection and instrument-level action attribution},pdfauthor={Yanchong Xue, Wanting Zhang, Lingtao Yu, Guochao Zhang},pdfsubject={Surgical action triplet segmentation in laparoscopic video}}
% Word body block 5
\section{Introduction}
\label{sec:1}

\begin{figure}[pos=ht,width=\columnwidth,align=\centering]
\centering
\includegraphics{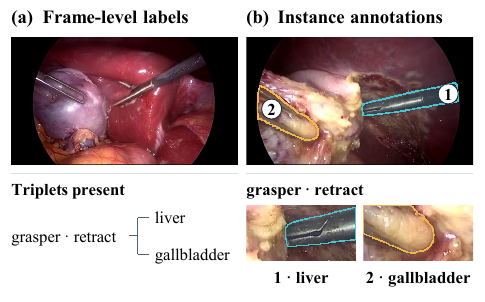}
\caption{The same two triplets in different training procedures. (a) Frame-level labels in video VID02, frame 002221. (b) Instance masks in video VID01, frame 001377. The insets show grasper 1 retracting the liver (cyan) and grasper 2 retracting the gallbladder (gold).}
\label{fig:1}
\end{figure}

% Word body block 6
A video system may recognize liver and gallbladder retraction in the same laparoscopic frame \parencite{r01,r02}. To label the instruments on screen, it must also determine which grasper retracts which organ \parencite{r03,r04}. The two instrument--verb--target (IVT) triplets in Fig.~\ref{fig:1} share an instrument type and a verb. Frame-level annotations identify both targets, but either assignment of those targets to the graspers gives the same pair of triplets. Surgical action triplet segmentation links each one to the mask of the instrument performing it \parencite{r05}. Can joint detection of masks and triplets improve if training also includes images for which only the triplets have been recorded?

% Word body block 7

% Word body block 9
CholecT50 records frame-level triplets in laparoscopic cholecystectomy videos \parencite{r01,r06}. CholecTriplet-Seg provides instance annotations for a subset of those frames \parencite{r05}. Of our 29 training procedures, the 21 with sparse mask annotations supplied 10.3\% of the instance-annotated frames and 99.9\% of the additional frame-labeled images. To measure what those images contributed to joint detection, we gave both runs in a pair the same sequence of instance-labeled frames and the same update schedule \parencite{r07}. One run also received the frame-labeled images. Some triplet classes appeared in the frame-labeled training images alone. For classes already represented in the instance annotations, the additional images supplied new examples of familiar actions. We evaluated these shared classes separately to determine whether detection also improved, on average, for actions already seen with masks.

% Word body block 10
The CholecTriplet2022 challenge evaluated whether a localized instrument box was paired with the action performed by that instrument \parencite{r03}. For mask-based detection, average precision (AP) is computed within each triplet class using the overlap between predicted and annotated masks \parencite{r08,r09}. The same mask can enter several class rankings and earn credit for its correct triplet even when a different triplet scores higher for that mask. An overlay showing one action per mask would display the higher-scoring, incorrect triplet. We therefore asked whether adding frame-labeled images increases the number of annotated instruments matched to a mask with the correct top-ranked triplet. A correction on one instrument can offset a new error on another, leaving a frame with the same number of correct labels on different instruments.

% Word body block 11
This study makes two contributions.

% Word body block 12
\begin{enumerate}[1.]
\item We add frame-level triplet supervision to two instance-trained models and use paired runs to measure the change in joint detection across triplet classes. Across eight test procedures, pooled AP rose for two fine-tuning seeds of our previously developed target-conditioned competition network (TarCoNet) and for Mask2Former-Triplet. Each gain persisted when we averaged AP over the 50 test classes represented in both training annotation sets.

% Word body block 13
\item We pair outcomes for the same annotated instrument across training conditions to count both gains and losses in correct action assignment. In frames where instruments of the same type had different triplets, detection AP rose in all three comparisons. The number of instruments assigned the correct top-ranked triplet increased in two comparisons and fell in one.
\end{enumerate}

% Word body block 14
\section{Related work}
\label{sec:2}

% Word body block 15
\subsection{Spatial grounding of surgical action triplets}
\label{sec:2.1}

% Word body block 16
Frame-level recognition scores candidate triplets for the image as a whole \parencite{r10,r11,r12}. Tripnet used instrument activation maps to guide verb and target recognition \parencite{r13}, and Rendezvous used attention to associate the three components \parencite{r01}. CholecTriplet2022 required each reported triplet to include a box around the tip of the instrument performing the action \parencite{r03}. Its association scores distinguished a poorly localized box carrying the correct triplet from a well-localized box carrying another instrument\textquoteright{}s triplet. The authors traced much of the low detection AP to insufficient box overlap. In one crowded scene, a model placed boxes on the correct instruments but assigned them the wrong actions.

% Word body block 17
\textcite{r14} represented an interaction with separate boxes for the instrument and the tissue in cataract and cholecystectomy videos. In CholecTriplet-Seg, a mask delineates the instrument and the triplet identifies the target by class. To build this dataset, \textcite{r05} aligned instrument masks from CholecInstanceSeg \parencite{r15} with CholecT50 frames and verified the verb and target for each mask. One of their baselines paired the frame-level predictions of Rendezvous with instrument masks predicted separately by Mask2Former \parencite{r16}. In their Mask2Former-Triplet baseline, each learned query represents a candidate instrument and predicts both its mask and scores for complete triplets.

% Word body block 18
\subsection{Learning from frame and instance annotations}
\label{sec:2.2}

% Word body block 19
\textcite{r17} trained a triplet detector with estimated instrument and tissue locations as spatial labels. In TargetFusionNet, a pretrained tissue segmentation model \parencite{r18} supplies coarse anatomical maps. Instrument queries attend to features derived from those maps when predicting the triplet for each mask \parencite{r05}. The maps locate six broad tissue classes that partly overlap with the 15 triplet targets. During training, the instance annotation names the tissue targeted by each instrument.

% Word body block 20
\textcite{r19} combined a multi-class instrument-aware transformer with an interaction graph (MCIT-IG). The transformer learns target representations from frame-level labels indicating which target classes are present. The graph predicts a verb for the link between a detected instrument and a target class. The authors trained the graph with pseudo-labels derived by matching a detected instrument\textquoteright{}s class to the instrument component of a recorded triplet. When two graspers perform different actions, either triplet matches both graspers by instrument class. The authors compared MCIT-IG with Rendezvous using boxes from the same Deformable DETR instrument detector \parencite{r20}, holding locations fixed while the models assigned and scored actions for each box.

% Word body block 21
In our additional training images, each recorded complete triplet is a positive label for the whole frame. We pool its predicted probabilities across instrument queries, leaving open which query accounts for its presence \parencite{r21,r22}. Instance-annotated frames provide the links between individual masks and actions. Within each pair, we hold the architecture, initial weights, instance-labeled training sequence and update schedule fixed. Both runs update the decoder, so adding frame-labeled images can change the masks as well as their triplet scores. We therefore evaluate the ranked detections and the fraction of annotated instruments matched to a mask with the correct top-ranked triplet \parencite{r23}.

% Word body block 22
\section{Materials and methods}
\label{sec:3}

% Word body block 23
\subsection{Procedures and annotations}
\label{sec:3.1}

% Word body block 24
CholecT50 records the instrument--verb--target (IVT) triplets present in annotated frames from laparoscopic cholecystectomies \parencite{r01}. In a subset of those frames, CholecTriplet-Seg pairs each annotated instrument mask with its complete triplet \parencite{r05}. We split the data by procedure \parencite{r24}. Of the 39 procedures in the public CholecTriplet-Seg training partition, we used 29 for fitting and 10 for checkpoint selection. We evaluated all models on the same eight procedures from the corresponding test partition (Table~\ref{tab:1}).

% Word body block 25
An instance-labeled frame was eligible if it contained at least one annotated instrument and every instance had a valid mask and a consistent triplet. Of 5,641 source test frames, 656 had empty annotations and lacked confirmation that the frame was instrument-free, and four had conflicting action labels for the same instrument. This left 4,981 frames and 8,923 instrument instances. Each instance is one observation in one frame.

% Word body block 26
\begin{table}[pos=t,width=\columnwidth]
\caption{Procedures and annotations by data split.}
\label{tab:1}
\centering
\setlength{\tabcolsep}{3.5pt}
\begin{tabularx}{\linewidth}{@{}Xrrr@{}}
\toprule
\textbf{Annotation unit} & \textbf{Train} & \textbf{Dev.} & \textbf{Test} \\
\midrule
Procedures & 29 & 10 & 8 \\
Instance-labeled frames & 15,327 & 5,449 & 4,981 \\
Instrument instances & 27,858 & 9,669 & 8,923 \\
Additional frame-labeled images & 41,829 & --- & --- \\
\bottomrule
\end{tabularx}
\par\smallskip
\begin{minipage}{\linewidth}
\raggedright
Dev., development set for checkpoint selection. The additional images came from 22 training procedures. Dashes indicate that only instance annotations were used.
\end{minipage}
\end{table}

\begin{figure}[pos=t,width=\columnwidth,align=\centering]
\centering
\includegraphics{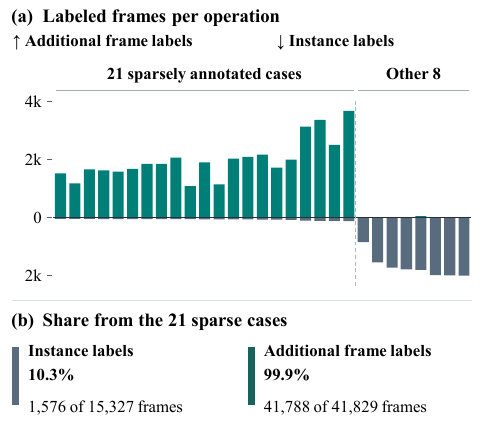}
\caption{Distribution of training annotations by procedure. (a) Each column is one procedure. Additional frame-labeled images appear above zero and instance-labeled images below, on the same scale (k = 1,000 frames). (b) The proportion of each annotation pool supplied by the 21 sparsely annotated procedures.}
\label{fig:2}
\end{figure}

% Word body block 29
The additional training pool comprised 41,829 distinct frames from 22 fitting procedures. Each had one to three recorded triplet classes and came from a frame without instance annotations. The two training pools were therefore disjoint. Most additional images came from procedures with sparse mask coverage (Fig.~\ref{fig:2}). The 21 most sparsely annotated procedures had 52--126 eligible instance-labeled frames apiece. Together they contributed 1,576 of the 15,327 instance-labeled frames and 41,788 of the 41,829 additional images.

% Word body block 30

% Word body block 32
\subsection{Instance and frame-level supervision of instrument queries}
\label{sec:3.2}

\begin{figure*}[pos=t,width=\textwidth,align=\centering]
\centering
\includegraphics{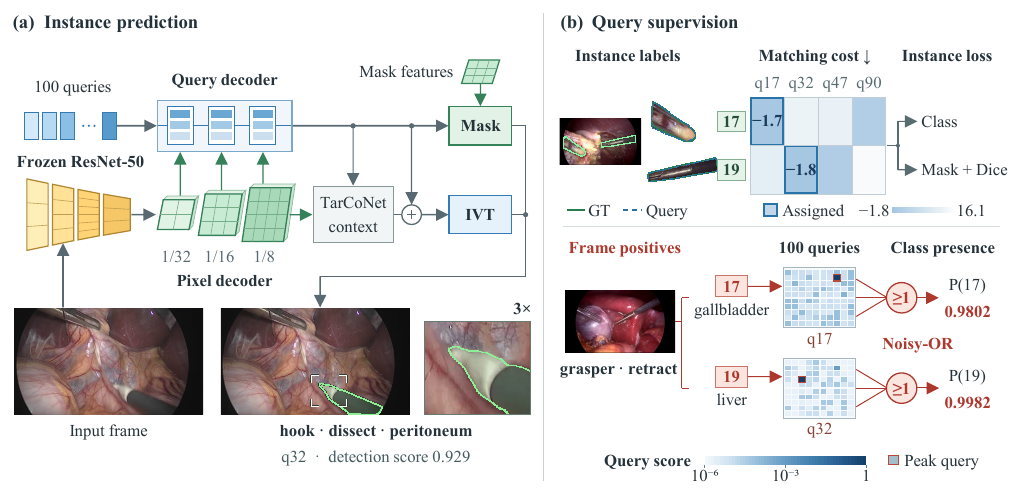}
\caption{Instance and frame-level supervision in TarCoNet. All examples use the model trained with frame labels and the second TarCoNet fine-tuning seed. The prefix q identifies a decoder query. GT denotes ground truth. (a) Query q32 segments the hook dissecting the peritoneum in test frame VID50/000082. (b) For the two graspers in training frame VID01/001377, the cost matrix shows the union of the two lowest-cost queries for each grasper. Blue boxes mark the assignments obtained using all 100 queries. Full-frame mask intersection over union (IoU) was 0.932 (q17) and 0.953 (q32). In a different training frame (VID02/002221), each grid shows the joint probabilities for one recorded triplet across the 100 queries. P(17) and P(19) are the pooled frame-level presence probabilities for the gallbladder- and liver-retraction triplet classes, respectively. Cells run from q0 to q99, left to right and row by row. Color shows joint probability on a shared logarithmic scale, and red outlines mark the largest responses.}
\label{fig:3}
\end{figure*}

% Word body block 33
Both models use a 50-layer residual image encoder (ResNet-50) \parencite{r25} and a Mask2Former decoder \parencite{r16} with 100 queries, each predicting an instrument mask and scores for 100 complete IVT classes from one frame (Fig.~\ref{fig:3}a). Our implementation of the Mask2Former-Triplet baseline of \textcite{r05} uses a single classifier over the 100 triplets and a no-object class for queries that represent no instrument.

% Word body block 34
We introduced TarCoNet for instance-supervised segmentation in our unpublished companion manuscript \textit{TarCoNet: Target-conditioned contextual competition for surgical action triplet segmentation}. At the final decoder layer, each instrument query attends to image features from the pixel decoder. We weight each query by its reliability, the product of its foreground probability and its predicted probability of a non-null target. Reliability-weighted disagreement between predicted target distributions sets the competition strength for each query. The other queries\textquoteright{} attention maps determine where the penalty falls, with more reliable queries contributing more (Appendix~\ref{app:A}). The model renormalizes the attention map and adds the resulting context vector to the query. The triplet and component classifiers read this refined query. The mask and foreground heads read the original query. Multiplying the foreground probability by the conditional triplet probability gives the joint score used below.

% Word body block 35

% Word body block 37
On instance-labeled frames, Hungarian matching \parencite{r26,r27} pairs queries with annotated instruments using classification costs and mask costs sampled at 12,544 points \parencite{r16} (Fig.~\ref{fig:3}b). Both models apply pointwise binary cross-entropy and Dice losses to matched masks \parencite{r16,r28,r29} and sum the losses from the final prediction and nine auxiliary predictions. TarCoNet trains foreground and complete-triplet classifiers, with auxiliary losses for instrument, verb and target classification. Mask2Former-Triplet uses weighted cross-entropy over its 101 classes. Each model retains its instance loss when frame labels are added. The additional loss acts on triplet scores that both models already produce.

% Word body block 38
On a frame-labeled image, any instrument query can account for a recorded triplet \parencite{r30}. Let \(p_{qc}\) be the probability that final query \(q\) represents an instrument performing triplet \(c\) in frame \(x\). We used noisy-OR pooling \parencite{r31} to estimate the probability that at least one query represents that triplet in the frame

% Word body block 39
\begin{equation}
\label{eq:presence-probability}
P(c\mid x) = 1 - \prod_{q=0}^{99}(1-p_{qc}).
\end{equation}

% Word body block 40
For the set \(Y_x\) of triplets recorded in that frame, the presence loss was

% Word body block 41
\begin{equation}
\label{eq:presence-loss}
L_{\mathrm{pres}}(x) = -\frac{1}{|Y_x|}\sum_{c\in Y_x}\log P(c\mid x).
\end{equation}

% Word body block 42
The denominator counts distinct recorded triplet classes. Each contributes one positive term, even if several instruments perform that action. We averaged the loss across images and added it to the instance loss with unit weight. We stopped the frame-loss gradient at the foreground probability, so frame labels trained conditional triplet predictions through the decoder. For Mask2Former-Triplet, we summed the 100 triplet probabilities to obtain the foreground probability and divided each by that sum to obtain the conditional distribution. Both models retained their usual outputs at inference.

% Word body block 43
For a secondary TarCoNet comparison, we used joint coverage in place of presence supervision on the same frame-labeled images. We averaged this loss across images and added it to the instance loss with the same unit weight. Let \(Z_q\) denote a query\textquoteright{}s categorical outcome under its predicted distribution over the 100 triplets and no-object. We treated the query outcomes as independent given the frame. The joint coverage loss was

% Word body block 44
\begin{equation}
\label{eq:coverage-loss}
L_{\mathrm{cov}}(x) = -\frac{1}{|Y_x|}\log \Pr\bigl(Y_x\subseteq\{Z_0,\ldots,Z_{99}\}\mid x\bigr).
\end{equation}

% Word body block 45
Coverage requires every recorded triplet to occur among the 100 query outcomes. We computed its probability exactly with subset-based dynamic programming \parencite{r22}, tracking which recorded classes had appeared after each query. The calculation allowed repeated classes, unlisted triplets and no-object outcomes. For a single recorded class, coverage is the event that the class occurs at least once, giving the same loss as Eq.~\eqref{eq:presence-loss}.

% Word body block 46
This equivalence applies to 17,060 of the 41,829 distinct frame-labeled images. The remaining 24,769 had two or three distinct positives, for which the objectives can differ. For example, when graspers retract the liver and the gallbladder, the presence loss scores each recorded triplet separately. Joint coverage sums the probabilities of assignments in which one query takes the liver-retraction label and another takes the gallbladder-retraction label. Any pair of distinct queries can supply those labels.

% Word body block 47
\subsection{Paired fine-tuning and checkpoint selection}
\label{sec:3.3}

% Word body block 48
We obtained the two starting checkpoints by training each architecture on the same 19 procedures drawn from the 29 used for fine-tuning (Appendix~\ref{app:A}). The 10,317 training frames contained 17,327 annotated instruments and included 957 frames with no annotated instrument. Both models started with an ImageNet-1K ResNet-50 \parencite{r32} and the same random initialization for their shared decoder parameters. With training seed 20260916, each model received only instance supervision for 20 epochs (25,800 updates at batch size eight). We used Adam with decoupled weight decay (AdamW) \parencite{r33}, with peak learning rates of \(10^{-5}\) for the encoder and \(10^{-4}\) for the remaining trainable parameters. We held the encoder\textquoteright{}s batch-normalization parameters and statistics fixed. The final weights of each architecture became its starting checkpoint for fine-tuning.

% Word body block 49
For each fine-tuning pair, both runs loaded the same model weights, started with a fresh optimizer and saw the same instance-labeled frames in the same order \parencite{r07}. One run also received eight frame-labeled images at each update. We repeated this comparison from the same TarCoNet checkpoint with fine-tuning seeds 20261116 and 20261117. At each seed, a third run used joint coverage on the same sequence of frame-labeled images. The Mask2Former-Triplet pair used its own checkpoint and the frame sequences for seed 20261116.

% Word body block 50
We resized images to a long side of 640 pixels at their original aspect ratio, normalized the red, green and blue channels using ImageNet statistics \parencite{r32} and flipped training images horizontally with probability 0.5. During paired fine-tuning, we froze the entire ResNet-50 encoder, including its normalization statistics. We fine-tuned the pixel and query decoders, prediction heads and, in TarCoNet, the context module. With AdamW \parencite{r33}, we increased the learning rate linearly to \(10^{-4}\) over 500 updates and then used cosine decay to \(10^{-5}\) \parencite{r34}. We clipped the gradient norm at 1 and used mixed-precision training with the 16-bit bfloat16 format \parencite{r35}.

% Word body block 51
Each epoch covered the 15,327 instance-labeled frames in batches of up to eight. For frame supervision, we took the first 15,328 images from a fresh random permutation of the additional pool each epoch, allowing reuse across epochs. Over 20 epochs, all runs completed 38,320 updates and 306,540 instance-labeled frame exposures. Frame supervision added 306,560 exposures. We compared pooled average precision for joint mask and triplet detection (Mask-IVT AP) on the ten development procedures at epochs 5, 10, 15 and 20. For each run, we selected the checkpoint with the highest unrounded development AP, choosing the earlier epoch in a tie, and evaluated it once on the eight test procedures.

% Word body block 52
\subsection{Joint detection and per-instrument action attribution}
\label{sec:3.4}

\begin{figure}[pos=t,width=\columnwidth,align=\centering]
\centering
\includegraphics{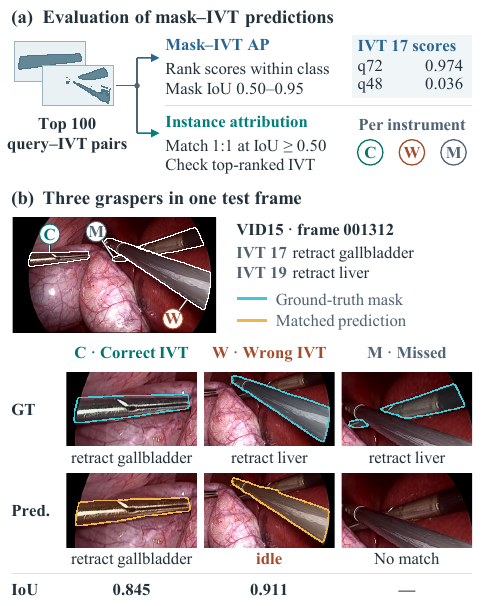}
\caption{Joint detection and attribution in test frame VID15/001312 with the second-seed TarCoNet model trained with frame labels. (a) Queries q72 and q48 provide two scored candidates for the same triplet. (b) The three annotated graspers illustrate a matched mask with a correct triplet (C), a matched mask with a wrong triplet (W) and a missed instrument (M). Query q72 correctly predicts gallbladder retraction. Query q32 overlaps the grasper retracting the liver at IoU 0.911 but predicts idle. The third grasper has no qualifying match. Each crop uses the same window for the annotation and prediction. IoUs use full-frame masks.}
\label{fig:4}
\end{figure}

% Word body block 53
The two evaluations start from the same mask--triplet candidates (Fig.~\ref{fig:4}a). For each frame, we ranked all 10,000 query--class pairs by joint triplet probability and kept the first 100. A query can therefore contribute the same mask under several triplet labels. We restored masks to the original image dimensions, retained pixels with positive mask logits and discarded empty masks without replacing them. The detection score was the joint triplet probability multiplied by the mean sigmoid mask probability over the retained pixels \parencite{r36}.

% Word body block 54

% Word body block 56
For pooled Mask-IVT AP, we combined detections from all eight test procedures and ranked them by score within each triplet class. We used the Common Objects in Context (COCO) mask evaluation protocol with 101 recall points and ten mask IoU thresholds from 0.50 to 0.95 in steps of 0.05 \parencite{r08,r37}. Each of the 59 classes with test ground truth had equal weight. To give each procedure equal weight, we also computed AP within each procedure and averaged the eight paired differences \parencite{r38,r39}. We repeated this average after omitting the procedure with the largest gain in each pair. To examine training-label coverage, we grouped the 59 classes by their presence in the two training annotation pools and compared their original class AP values. Fifty occurred in both pools, five only in the frame-level pool and four in neither. For each group, we divided the sum of the class AP changes by the group size to obtain its mean change, and by 59 to obtain its contribution to the pooled change.

% Word body block 57
For action attribution, we kept each distinct query with a nonempty mask among the retained candidates. We matched these queries to annotated instruments within each frame, using mask geometry alone. The one-to-one assignment maximized total mask IoU over pairs with IoU \(\geq\) 0.50. We then read each matched query\textquoteright{}s highest-probability foreground triplet (Fig.~\ref{fig:4}b). We counted matches with the correct complete triplet (C), matches with a wrong triplet (W) and instruments without a qualifying match (M). The attribution rate was the number of correct assignments divided by the total number of annotated instruments, including misses.

% Word body block 58
We grouped the annotated instruments in each test frame by instrument type. A frame qualified as difficult if any group contained two or more distinct complete triplets. We computed Mask-IVT AP across all 639 qualifying frames and used all 1,642 annotated instruments as the denominator for attribution. For each instance, we paired its C, W or M outcomes across training conditions to count gains and losses in correct assignments.

% Word body block 59
A post hoc sensitivity analysis focused on the 1,370 instruments belonging to the groups that made these frames difficult. Every member of a qualifying group was included, even if some shared the same triplet. All three graspers in Fig.~\ref{fig:4}b qualified, for example, because one retracted the gallbladder and the other two retracted the liver. We retained each member\textquoteright{}s original full-frame match or miss and recomputed attribution alone, dividing the number of correct assignments among these members by 1,370.

% Word body block 60
Two further post hoc checks used all 1,642 annotated instruments in the difficult frames. For each matched query with an incorrect first choice, we looked for the instrument\textquoteright{}s annotated triplet among the other retained candidates for that query. We also omitted each procedure in turn and recalculated the paired difference in correct assignment rates over the remaining instruments.

% Word body block 61
\section{Results}
\label{sec:4}

% Word body block 62
\subsection{Joint detection with additional frame labels}
\label{sec:4.1}

% Word body block 63
Adding images labeled for triplet presence improved pooled Mask-IVT AP in all three paired comparisons across the eight test procedures (Table~\ref{tab:2}). For TarCoNet, AP rose from 11.726 to 14.681 with the first fine-tuning seed and from 12.238 to 14.892 with the second, gains of 2.955 and 2.654 points over instance-only training. Mask2Former-Triplet gained 1.632 points, from 10.095 to 11.727.

% Word body block 64
\begin{table*}[pos=t,width=\textwidth]
\caption{Pooled Mask-IVT AP at the checkpoint selected for each run.}
\label{tab:2}
\centering
\begin{tabularx}{\linewidth}{@{}lXrrrr@{}}
\toprule
\textbf{Configuration / seed} & \textbf{Training supervision} & \textbf{Epoch} & \textbf{Development AP} & \textbf{Test AP} & \textbf{\(\Delta\) Test AP} \\
\midrule
\multirow{3}{*}{\makecell[l]{TarCoNet\\20261116}} & Instance only & 20 & 15.689 & 11.726 & --- \\
 & + Frame presence\(\dagger\) & 10 & 17.234 & \textbf{14.681} & +2.955 \\
 & + Joint coverage & 15 & 17.679 & 13.682 & +1.957 \\
\addlinespace[4pt]
\multirow{3}{*}{\makecell[l]{TarCoNet\\20261117}} & Instance only & 20 & 15.319 & 12.238 & --- \\
 & + Frame presence\(\dagger\) & 10 & 17.375 & 14.892 & +2.654 \\
 & + Joint coverage & 10 & 17.506 & \textbf{15.597} & +3.359 \\
\addlinespace[4pt]
\multirow{2}{*}{\makecell[l]{Mask2Former-Triplet\\20261116}} & Instance only & 10 & 14.397 & 10.095 & --- \\
 & + Frame presence\(\dagger\) & 15 & 16.820 & \textbf{11.727} & +1.632 \\
\bottomrule
\end{tabularx}
\par\smallskip
\begin{minipage}{\linewidth}
\raggedright
\(\Delta\) gives the test AP difference from instance-only training within each model and seed. \(\dagger\) marks the added supervision in the three presence comparisons. Bold marks the highest test AP in each group. The two TarCoNet seeds shared one initialization. Both Mask2Former-Triplet conditions shared a separate initialization.
\end{minipage}
\end{table*}

\begin{figure}[pos=t,width=\columnwidth,align=\centering]
\centering
\includegraphics{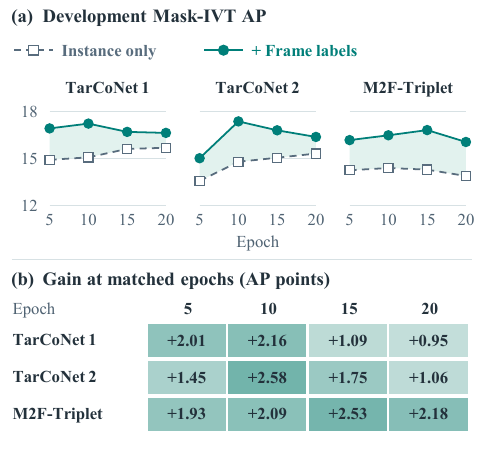}
\caption{Development Mask-IVT AP at four matched training epochs. (a) Shading spans the difference between instance-only training and training with frame-level presence supervision at the same epoch. (b) Each cell gives the paired difference in AP points. TarCoNet 1 and 2 denote seeds 20261116 and 20261117. M2F-Triplet denotes Mask2Former-Triplet, seed 20261116.}
\label{fig:5}
\end{figure}

% Word body block 67
The two training conditions reached their best development AP at different epochs within each pair. At matched epochs (5, 10, 15 and 20), development AP favored presence supervision in every pair. These 12 paired differences ranged from 0.951 to 2.581 points (Fig.~\ref{fig:5}). In the secondary TarCoNet comparison, replacing presence supervision with joint coverage on the same additional frames lowered test AP by 0.999 points for the first seed and raised it by 0.705 for the second. The added presence supervision took about five extra hours per fit on the same workstation, including development evaluations and analysis of the selected checkpoint.

% Word body block 68

% Word body block 70
\subsection{Detection gains across procedures and triplet classes}
\label{sec:4.2}

\begin{figure*}[pos=t,width=\textwidth,align=\centering]
\centering
\includegraphics{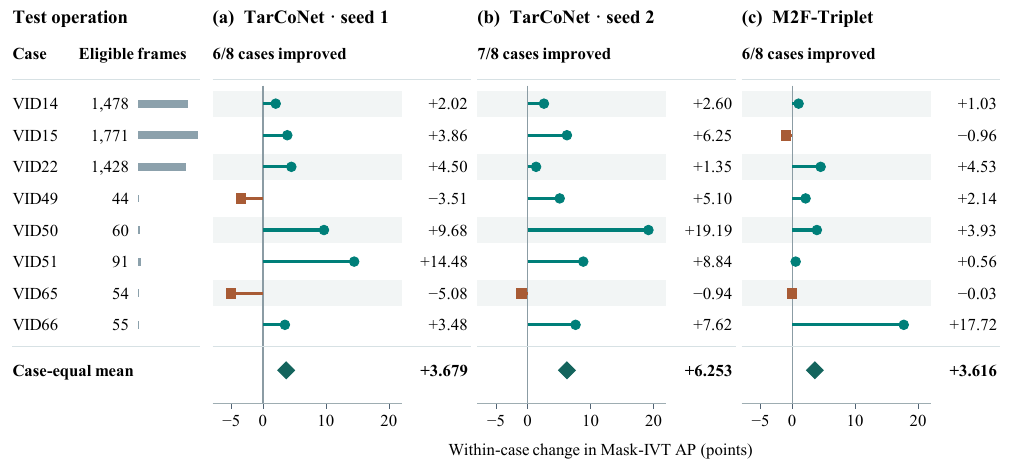}
\caption{Change in Mask-IVT AP for each test procedure after frame labels were added. The bars at left give the number of eligible frames. M2F-Triplet denotes Mask2Former-Triplet. In each model panel, values to the right of zero favor frame supervision. Diamonds give the mean paired difference across the eight procedures, weighting each procedure equally.}
\label{fig:6}
\end{figure*}

% Word body block 71
Three of the eight test procedures supplied 4,677 of the 4,981 eligible frames, so we examined the change in AP within each procedure (Fig.~\ref{fig:6}). With the additional frame labels, AP improved in six procedures for the first TarCoNet seed, seven for the second and six for Mask2Former-Triplet. AP fell on VID65 in all three comparisons. Giving each procedure equal weight yielded mean gains of 3.679, 6.253 and 3.616 AP points, respectively. After we omitted the procedure with the largest gain in each comparison, the mean gains across the remaining seven were 2.137, 4.405 and 1.600 points.

% Word body block 72

% Word body block 75
\begin{figure}[pos=!b,width=\columnwidth,align=\centering]
\centering
\includegraphics{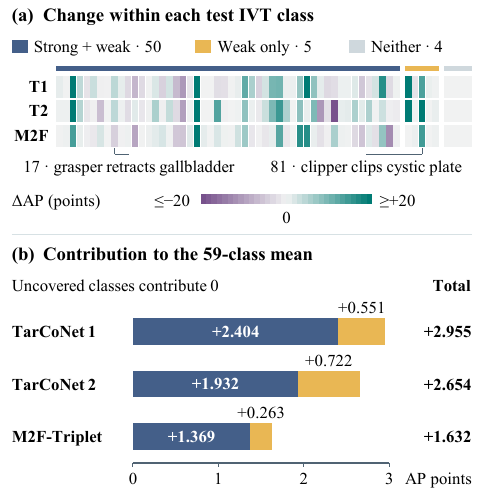}
\caption{Test triplet classes grouped by training-label coverage. (a) Each column is one class, ordered by triplet ID within its group. Strong and weak denote instance and frame-level training labels, respectively. Each cell shows the change in class AP after frame labels were added, with colors saturating at \(\pm\)20 points. The two labeled triplets are the most frequent test classes in their respective groups. (b) Contributions use the unrounded class differences and a common denominator of 59 classes. T1 and T2 denote the two TarCoNet seeds and M2F denotes Mask2Former-Triplet.}
\label{fig:7}
\end{figure}

% Word body block 74
The detection gains extended to triplets for which instance annotations were already available (Fig.~\ref{fig:7}). Across the 50 test classes represented in both training annotation sets, mean class AP increased by 2.837 and 2.280 points for the two TarCoNet seeds and by 1.616 points for Mask2Former-Triplet. AP improved for 29--31 of these 50 classes in each comparison. When all 59 test classes were included in the denominator, the shared classes contributed 2.404, 1.932 and 1.369 points to the respective pooled gains. The five classes seen only in the frame-labeled pool were also absent from the instance annotations used to train the starting checkpoints. They accounted for 42 test instances and had larger mean gains per class (6.502, 8.518 and 3.103 AP points, respectively). The four classes absent from both pools contributed zero.

% Word body block 85
\begin{figure*}[pos=!b,width=\textwidth,align=\centering]
\centering
\includegraphics{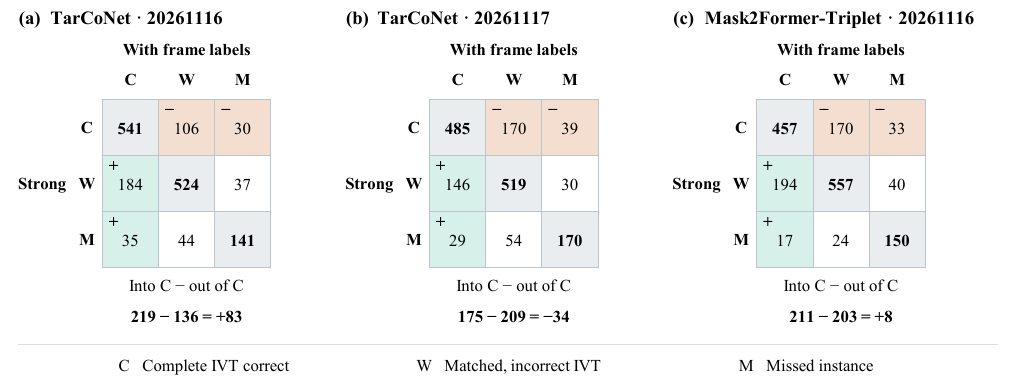}
\caption{Paired attribution outcomes for the same 1,642 annotated instrument instances across 639 difficult frames. Rows give the outcome under instance-only training and columns the outcome with frame-level presence supervision. C denotes a match with the correct triplet, W a match with a wrong triplet and M an unmatched instrument. The marked cells count instruments that gained (+) or lost (\(-\)) a correct assignment.}
\label{fig:8}
\end{figure*}

% Word body block 77
\subsection{Action attribution to individual instruments}
\label{sec:4.3}

% Word body block 78
Detection AP rose in all three comparisons on the 639 difficult frames, each of which contained instruments of the same type with different triplets (Table~\ref{tab:3}). Across all 1,642 annotated instruments in those frames, the correct assignment rate rose by 5.05 percentage points for the first TarCoNet seed, fell by 2.07 for the second and rose by 0.49 for Mask2Former-Triplet. Across the full test set of 8,923 instances, the corresponding changes were +3.73, \(-\)0.44 and +4.63 percentage points.

% Word body block 79
\begin{table}[pos=t,width=\columnwidth]
\caption{Detection and action attribution in 639 difficult test frames.}
\label{tab:3}
\centering
\setlength{\tabcolsep}{3.5pt}
\begin{tabularx}{\linewidth}{@{}Xrrrr@{}}
\toprule
\textbf{Training} & \textbf{AP \(\uparrow\)} & \textbf{C \(\uparrow\)} & \textbf{W} & \textbf{M} \\
\midrule
\addlinespace[3pt]
\multicolumn{5}{@{}p{\dimexpr\linewidth-2\tabcolsep\relax}@{}}{\textbf{TarCoNet \(\cdot\) 20261116}\newline \(\Delta\)AP +4.577 points, \(\Delta\) correct +5.05 pp} \\
Strong & 11.296 & 677 & 745 & 220 \\
+ Frame & \textbf{15.872} & \textbf{760} & 674 & 208 \\
\addlinespace[3pt]
\multicolumn{5}{@{}p{\dimexpr\linewidth-2\tabcolsep\relax}@{}}{\textbf{TarCoNet \(\cdot\) 20261117}\newline \(\Delta\)AP +3.178 points, \(\Delta\) correct \(-\)2.07 pp} \\
Strong & 12.469 & \textbf{694} & 695 & 253 \\
+ Frame & \textbf{15.647} & 660 & 743 & 239 \\
\addlinespace[3pt]
\multicolumn{5}{@{}p{\dimexpr\linewidth-2\tabcolsep\relax}@{}}{\textbf{Mask2Former-Triplet \(\cdot\) 20261116}\newline \(\Delta\)AP +2.569 points, \(\Delta\) correct +0.49 pp} \\
Strong & 12.478 & 660 & 791 & 191 \\
+ Frame & \textbf{15.047} & \textbf{668} & 751 & 223 \\
\bottomrule
\end{tabularx}
\par\smallskip
\begin{minipage}{\linewidth}
\raggedright
Strong denotes instance-only training. + Frame adds frame-level triplet presence supervision. Each row covers 1,642 annotated instances. C and W count matched masks with correct and wrong triplets, respectively. M counts missed instruments. Arrows (\(\uparrow\)) indicate that higher values are better. Bold marks the higher AP and correct count in each pair. \(\Delta\) correct gives the change in the correct assignment rate in percentage points (pp).
\end{minipage}
\end{table}

% Word body block 82
For the second TarCoNet seed, AP on the difficult frames rose by 3.178 points and the number of instruments with a qualifying mask match increased from 1,389 to 1,403. The number of matched instruments assigned a wrong triplet rose by 48 (695 to 743), exceeding the net gain of 14 matches. Correct assignments consequently fell from 694 to 660. In the run with frame supervision, 425 of the 743 matched instruments with a wrong first choice (57.2\%) still had the annotated triplet among the candidates for the same query (Table~\ref{tab:B.1}). Counting both first choices and alternatives, the number of matched instruments with a retained correct triplet fell from 1,167 to 1,085.

% Word body block 83
In the post hoc sensitivity analysis, we retained the original matches and misses for the 1,370 instruments belonging to same-type groups with different triplets. Correct assignments rose from 589 to 656 for the first TarCoNet seed and fell from 600 to 580 for the second. For Mask2Former-Triplet, the count rose from 597 to 605. These changes in attribution rate (+4.89, \(-\)1.46 and +0.58 percentage points, respectively) followed the same directions as in the primary analysis of all 1,642 instruments.

% Word body block 84
Across all 1,642 instruments in the difficult frames, Mask2Former-Triplet produced eight more correct assignments with frame supervision. For 414 instruments, only one of the two models assigned the correct triplet. With frame supervision, 211 gained a correct assignment and 203 lost one (Fig.~\ref{fig:8}). Most of these changes involved instruments with a qualifying mask match in both runs. Of the 211 gains, 194 corrected a wrong triplet. Of the 203 losses, 170 replaced a correct triplet with a wrong one. The small net gain for Mask2Former-Triplet changed sign when either VID15 or VID22 was omitted. Both TarCoNet comparisons retained their respective directions after any single procedure was omitted (Appendix~\ref{app:B}).

\begin{figure*}[pos=t,width=\textwidth,align=\centering]
\centering
\includegraphics{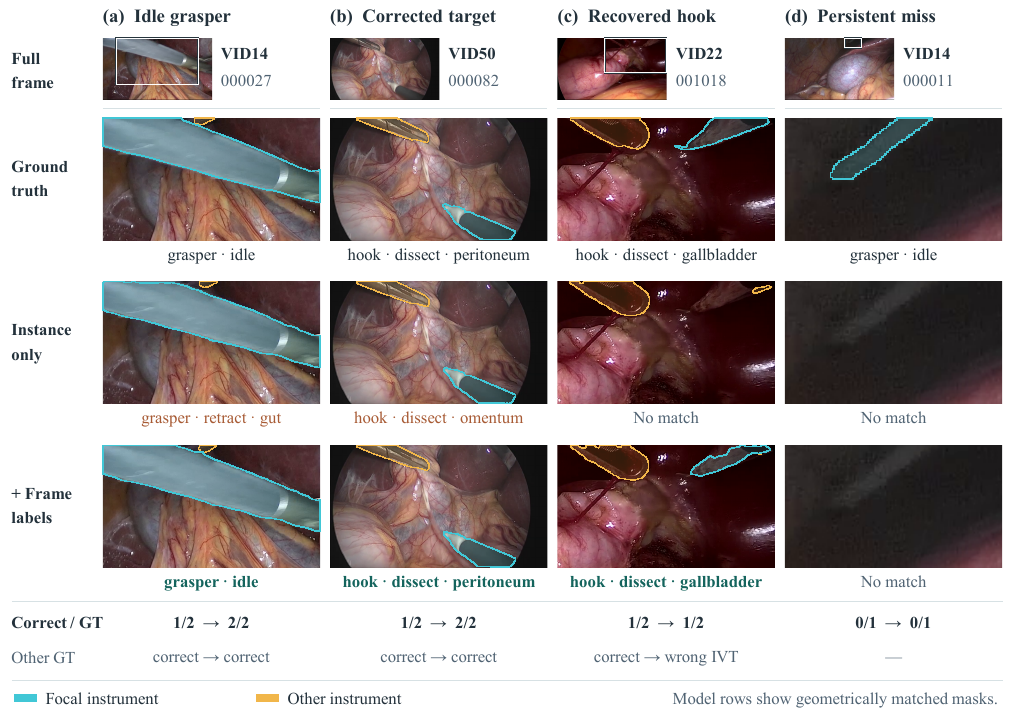}
\caption{Action assignments in four test frames from the second TarCoNet seed. Within each column, the three rows share a crop. Cyan marks the focal instrument and gold the companion. Model rows show masks matched at IoU \(\geq\) 0.50. Correct / GT gives the number of correct assignments divided by the number of annotated instruments in the full frame. Panels (a) and (d) show the first difficult and first single-instrument frames in annotation order. For (b) and (c), we examined two-instrument frames from other procedures with a dissecting hook covering at least 3,500 pixels. We searched in procedure and frame order. Panel (b) shows the first target correction with a correctly labeled companion in procedures with at most 100 eligible frames. Panel (c) shows the first recovered hook with a newly misclassified companion in procedures with at least 1,000 eligible frames.}
\label{fig:9}
\end{figure*}

% Word body block 87
Four examples from the full test set illustrate the second TarCoNet comparison (Fig.~\ref{fig:9}). In panel (b), the predicted hook mask closely matched the annotation under both training conditions (mask IoU 0.976 and 0.968). The instance-only model retained dissection of the peritoneum as a candidate for its hook mask but ranked dissection of the omentum first. With frame supervision, the correct peritoneum triplet ranked first. In panel (c), the model trained with frame labels recovered a previously missed hook dissecting the gallbladder. In the same frame, it assigned the wrong target, the liver, to the grasper retracting the gallbladder. The correctly labeled instrument changed from the grasper to the hook, leaving both models with one correct assignment out of two.

% Word body block 88

% Word body block 90
\section{Discussion}
\label{sec:5}

% Word body block 91
The paired runs measured the gain from using the additional images together with their recorded triplets under a fixed instance-supervised training schedule. Procedures with sparse mask annotations supplied nearly all the added images (Fig.~\ref{fig:2}). In each comparison, the 50 triplet classes represented in both annotation pools accounted for most of the gain in pooled Mask-IVT AP (Fig.~\ref{fig:7}). Additional views of these actions may help a detector recognize a familiar interaction \parencite{r40} as instrument position or target appearance changes. Training with the extra frames and their presence labels took about five more hours per fit on our workstation at the same number of optimizer updates. On the same additional images, switching from presence supervision to joint coverage raised test AP for one TarCoNet seed and lowered it for the other.

% Word body block 92
Consider the two graspers in Fig.~\ref{fig:1}b, one retracting the liver and the other the gallbladder. Suppose that each grasper is matched to a different query and both queries rank the correct triplet first. If we hold the masks fixed and exchange the two queries\textquoteright{} complete vectors of joint triplet probabilities, each mask now carries the other grasper\textquoteright{}s target. For each triplet class, the exchange simply reorders two factors in the noisy-OR product in Eq.~\eqref{eq:presence-probability}. The frame-level presence loss is identical for the two assignments. On instance-labeled frames, the annotation links each triplet to the mask of the grasper performing it.

% Word body block 93
In CholecTriplet2022, \textcite{r03} showed how a well-localized instrument-tip box could carry another instrument\textquoteright{}s action in a crowded frame. Using the annotations of \textcite{r05}, we could check the predicted mask against the instrument outline and the top-ranked triplet against that instrument\textquoteright{}s action. For the second TarCoNet seed, Mask-IVT AP rose by 3.178 points on the 639 difficult frames (Table~\ref{tab:3}). Fewer matched instruments retained the correct triplet even when we counted every candidate on their matched masks. Classwise AP depends on the rank of each detection among predictions of the same triplet and on its mask overlap at each evaluation threshold. A correct detection can move ahead of false positives within its triplet class while another triplet still ranks first on that instrument\textquoteright{}s mask. The hook in Fig.~\ref{fig:9}b illustrates the distinction in a separate example from the full test set. Its mask could enter the ranking for dissection of the peritoneum even though the instance-only model would display the omentum as its target.

% Word body block 94
The main analysis counted every annotated instrument in a difficult frame, including those outside the same-type groups performing different actions. The post hoc analysis retained the original matches and misses for the 1,370 members of those groups. Among these instruments, the second TarCoNet seed yielded 20 fewer correct assignments, while the first seed and Mask2Former-Triplet each yielded more. For an overlay that shows one action per mask, a grasper labeled with the wrong target and a grasper without a qualifying mask both count against correct attribution. The same evaluation on cholecystectomies from another center could test whether the detection gain carries over \parencite{r38,r41}. Pairing outcomes for the same instruments would also show how many gain a correct label when the model changes and how many lose one.

% Word body block 95
\section{Conclusion}
\label{sec:6}

% Word body block 96
Adding images labeled for triplet presence to instance-supervised training improved joint mask and triplet detection in both model configurations. The gain persisted in each comparison when we averaged AP over the 50 test classes already represented in the instance-labeled training data. In frames where instruments of the same type had different triplets, detection AP rose in all three paired comparisons, while the number of instruments assigned the correct triplet increased in two and fell in one. For systems that display one action per instrument, we recommend reporting detection AP alongside the proportion of all annotated instruments matched to a predicted mask with the correct top-ranked triplet.

% Word body block 97
\appendix
\section{Model configuration and replication of the paired runs}
\label{app:A}

% Word body block 98
\textbf{Procedure identifiers.} The numeric suffixes below refer to the public video identifiers (e.g., 01 denotes VID01). The two starting models used 01, 02, 04, 05, 06, 12, 27, 31, 32, 36, 40, 43, 47, 52, 57, 60, 62, 73, 79. Fine-tuning added 18, 25, 42, 48, 56, 68, 70, 75, 80, 92. The development procedures were 08, 10, 13, 23, 26, 35, 74, 78, 96, 103. The test procedures were 14, 15, 22, 49, 50, 51, 65, 66. Frame-level labels are available through \href{https://github.com/CAMMA-public/cholect50/blob/master/docs/README-Downloads.md}{CAMMA\textquoteright{}s CholecT50 data access page} and instance annotations through \href{https://doi.org/10.7303/syn70783776.1}{CholecTriplet-Seg, version 1, on Synapse}.

% Word body block 99
\textbf{TarCoNet context.} The 256-dimensional final queries read stride-4 pixel features pooled over 4 \(\times\) 4 cells, excluding padding. After layer normalization, bias-free projections yield 64-dimensional queries and keys and 256-dimensional values. We divide each query--key dot product by eight and apply a softmax over valid locations. For each query, we sum its pairwise disagreements with the other queries. Each term is one minus the cosine similarity of the 14 non-null target probabilities, weighted by the product of the two query reliabilities. We floor the cosine denominator at \(10^{-6}\) and clip the similarity to the unit interval. Dividing the sum by one plus itself gives the competition strength. At each location, the penalty equals this strength times the number of valid locations times the reliability-weighted mean attention of the other queries. If their total reliability is zero, the penalty is zero. We divide the original attention by one plus the penalty and normalize over valid locations. A linear projection maps the resulting weighted mean of the values back to the query. Gradients pass through the attention maps and projection, with the reliability and disagreement weights held fixed during backpropagation.

% Word body block 100
\textbf{Instance supervision.} Both models weight the class, mask cross-entropy and Dice matching costs by 2, 5 and 5, respectively, and give unmatched queries a classification weight of 0.1. TarCoNet uses coefficients of 2 for each of its foreground and semantic losses and 5 for each mask loss. Within the semantic loss, the complete-triplet term has unit weight and the weight on each component term is half the ratio of the natural logarithms of 100 and 900 (approximately 0.3385). TarCoNet averages its instance losses by image. For Mask2Former-Triplet, we adapted the baseline of \textcite{r05} (\href{https://github.com/labdeeman7/target_fusion_net/blob/ec96e004c9bd86e0434f9855dbc12e5e363097cc/configs/mask2former/mask2former_r50_8xb2-lsj-50e_mask2former_triplet.py}{Git commit ec96e00}) to the same Transformers implementation. Its 101-class cross-entropy and mask losses use batch-level denominators.

% Word body block 101
\textbf{Checkpoint training.} The common initialization used the Torchvision ImageNet-1K V2 weights for ResNet-50 and seed 20260915 for the shared random parameters. TarCoNet used seeds 20264917 and 20265917 for its auxiliary heads and context module, respectively. The context query, key and value projections were initialized from a zero-mean normal distribution with standard deviation 0.02. The context output projection started at zero. Mask2Former-Triplet copied the 100 common class rows and initialized the background row with seed 20266917. During instance-supervised training, we used the image preprocessing in \S\ref{sec:3.3}, 16-bit floating-point (FP16) mixed precision and 500 linear warm-up updates followed by cosine decay to 1\% of each group\textquoteright{}s peak rate. In both training stages, AdamW used weight decay 0.05, with zero decay on normalization and embedding parameters. The SHA-256 digests below identify the complete checkpoint files loaded for fine-tuning.

% Word body block 102
{\raggedright \textbf{TarCoNet.} \allowbreak{}\mbox{\nolinkurl{ac98dd6d}}\allowbreak{}\mbox{\nolinkurl{aac57c63}}\allowbreak{}\mbox{\nolinkurl{d1d94387}}\allowbreak{}\mbox{\nolinkurl{d1422441}}\allowbreak{}\mbox{\nolinkurl{9ae9a893}}\allowbreak{}\mbox{\nolinkurl{a5a9c126}}\allowbreak{}\mbox{\nolinkurl{de1bf9c9}}\allowbreak{}\mbox{\nolinkurl{4a4b1f84}}\par}

% Word body block 103
{\raggedright \textbf{Mask2Former-Triplet.} \allowbreak{}\mbox{\nolinkurl{24ad24f3}}\allowbreak{}\mbox{\nolinkurl{5471bdc5}}\allowbreak{}\mbox{\nolinkurl{1e220d0f}}\allowbreak{}\mbox{\nolinkurl{61007f04}}\allowbreak{}\mbox{\nolinkurl{c942fad3}}\allowbreak{}\mbox{\nolinkurl{aa1358f4}}\allowbreak{}\mbox{\nolinkurl{2b68dad8}}\allowbreak{}\mbox{\nolinkurl{977c9bf2}}\par}

% Word body block 104
\textbf{Frame order and augmentation.} We ordered each training pool lexicographically by frame key (e.g., t50\_\allowbreak{}VID01\_\allowbreak{}000000). Each epoch, we permuted the instance-labeled pool with NumPy\textquoteright{}s PCG64 generator, using the fine-tuning seed plus 100003 times the zero-based epoch index. We added 10001 to this value to seed the frame-labeled permutation and took its first 15,328 entries. A frame was flipped horizontally when the low bit of the first SHA-256 byte of the UTF-8 string \textquotedblleft{}seed|epoch|frame\_key|hflip\textquotedblright{} was 1, using the original fine-tuning seed for both streams, the zero-based epoch index and the frame key. Runs used PyTorch 2.7.1 with CUDA 12.8, Transformers 4.57.1 and timm 1.0.9.

% Word body block 105
\section{Action candidates and procedure sensitivity in difficult frames}
\label{app:B}
\setcounter{table}{0}
\renewcommand{\thetable}{B.\arabic{table}}
\renewcommand{\theHtable}{B.\arabic{table}}

% Word body block 106
\begin{table*}[pos=t,width=\textwidth]
\caption{Mask matches and retention of the annotated triplet for all instruments in difficult frames.}
\label{tab:B.1}
\centering
\begin{tabularx}{\linewidth}{@{}XXllll@{}}
\toprule
\textbf{Model / seed} & \textbf{Training labels} & \makecell[l]{\textbf{Correct}\\\textbf{first choice}} & \makecell[l]{\textbf{Correct}\\\textbf{alternative}} & \makecell[l]{\textbf{Correct triplet}\\\textbf{absent}} & \textbf{Unmatched} \\
\midrule
TarCoNet 1 & Instance & 677 & 527 & 218 & 220 \\
TarCoNet 1 & Instance + frame & 760 & 433 & 241 & 208 \\
TarCoNet 2 & Instance & 694 & 473 & 222 & 253 \\
TarCoNet 2 & Instance + frame & 660 & 425 & 318 & 239 \\
Mask2Former-Triplet & Instance & 660 & 429 & 362 & 191 \\
Mask2Former-Triplet & Instance + frame & 668 & 493 & 258 & 223 \\
\bottomrule
\end{tabularx}
\par\smallskip
\begin{minipage}{\linewidth}
\raggedright
Each row accounts for all 1,642 annotated instruments in 639 frames. The first three outcome columns require a one-to-one mask match at IoU \(\geq\) 0.50. A correct alternative means the annotated triplet was retained on the matched query and a different triplet was selected first. Unmatched instruments are counted separately. TarCoNet 1 and 2 denote fine-tuning seeds 20261116 and 20261117.
\end{minipage}
\end{table*}

% Word body block 109
\textbf{Influence of individual procedures.} VID14, VID15 and VID22 contributed 1,557 of the 1,642 instruments in the difficult frames. After omitting one of the eight procedures at a time, the change in correct assignment rate ranged from +2.85 to +6.86 percentage points for the first TarCoNet seed, \(-\)2.40 to \(-\)1.62 for the second and \(-\)0.39 to +2.90 for Mask2Former-Triplet. Each difference uses the same remaining instruments under both training conditions.

\section*{Declaration of competing interest}
The authors declare no conflict of interest.

\section*{Funding}
The authors received no specific funding for this work.

\section*{Data availability}
Frame-level triplet annotations used in this study are available through the \href{https://github.com/CAMMA-public/cholect50/blob/master/docs/README-Downloads.md}{CAMMA CholecT50 data access page} \parencite{data_cholec50}. Instrument instance annotations are available from \href{https://doi.org/10.7303/syn70783776.1}{CholecTriplet-Seg, version 1, on Synapse} \parencite{data_cholecseg}.

\section*{Code availability}
The code supporting this study is being prepared for public release on GitHub.

\section*{Declaration of generative AI and AI-assisted technologies in the manuscript preparation process}
During the preparation of this work, the authors used ChatGPT (OpenAI) to assist with language editing and improve the readability of the manuscript. The authors reviewed and edited the resulting content as needed and take full responsibility for the content of the article.

% APA 7 reference list rendered with citation-style-language/styles APA and citeproc-js.
% Use in the location where BibLaTeX would print the reference list.
\section*{References}
\begingroup
\normalfont\fontsize{8pt}{10pt}\selectfont
\setlength{\emergencystretch}{1em}
\begin{list}{}{% APA hanging indent adapted to the review manuscript column width.
  \setlength{\leftmargin}{1em}%
  \setlength{\itemindent}{-1em}%
  \setlength{\itemsep}{0pt}%
  \setlength{\parsep}{0pt}%
  \setlength{\topsep}{0pt}%
}
% data_cholecseg
\item \textnormal{[dataset]} Alabi, O. (2025). \textit{CholecTriplet-Seg} (Version 1) [Data set]. Synapse. \url{https://doi.org/10.7303/syn70783776.1}

% r15
\item Alabi, O., Toe, K. K. Z., Zhou, Z., Budd, C., Raison, N., Shi, M., \& Vercauteren, T. (2025). CholecInstanceSeg: A tool instance segmentation dataset for laparoscopic surgery. \textit{Scientific Data}, \textit{12}(1), Article 825. \url{https://doi.org/10.1038/s41597-025-05163-w}

% r05
\item Alabi, O., Wei, M., Budd, C., Vercauteren, T., \& Shi, M. (2026). Grounding surgical action triplets with instrument instance segmentation: A dataset and target-aware fusion approach. \textit{International Journal of Computer Assisted Radiology and Surgery}, \textit{21}(5), 901--908. \url{https://doi.org/10.1007/s11548-026-03596-1}

% r18
\item Bati\'{c}, D., Holm, F., \"{O}zsoy, E., Czempiel, T., \& Navab, N. (2024). EndoViT: Pretraining vision transformers on a large collection of endoscopic images. \textit{International Journal of Computer Assisted Radiology and Surgery}, \textit{19}(6), 1085--1091. \url{https://doi.org/10.1007/s11548-024-03091-5}

% r07
\item Bouthillier, X., Delaunay, P., Bronzi, M., Trofimov, A., Nichyporuk, B., Szeto, J., Mohammadi Sepahvand, N., Raff, E., Madan, K., Voleti, V., Ebrahimi Kahou, S., Michalski, V., Arbel, T., Pal, C., Varoquaux, G., \& Vincent, P. (2021). Accounting for variance in machine learning benchmarks. In A. Smola, A. Dimakis, \& I. Stoica (Eds.), \textit{Proceedings of Machine Learning and Systems} (Vol. 3, pp. 747--769). \url{https://proceedings.mlsys.org/paper_files/paper/2021/hash/0184b0cd3cfb185989f858a1d9f5c1eb-Abstract.html}

% r27
\item Carion, N., Massa, F., Synnaeve, G., Usunier, N., Kirillov, A., \& Zagoruyko, S. (2020). End-to-end object detection with transformers. In A. Vedaldi, H. Bischof, T. Brox, \& J.-M. Frahm (Eds.), \textit{Computer Vision -- ECCV 2020} (Vol. 12346, pp. 213--229). Springer. \url{https://doi.org/10.1007/978-3-030-58452-8_13}

% r10
\item Chen, Y., He, S., Jin, Y., \& Qin, J. (2023). Surgical activity triplet recognition via triplet disentanglement. In H. Greenspan, A. Madabhushi, P. Mousavi, S. Salcudean, J. Duncan, T. Syeda-Mahmood, \& R. Taylor (Eds.), \textit{Medical Image Computing and Computer Assisted Intervention -- MICCAI 2023} (Vol. 14228, pp. 451--461). Springer. \url{https://doi.org/10.1007/978-3-031-43996-4_43}

% r39
\item Chen, Y., Wang, K.-N., Tayupo, D., Huaulm\'{e}, A., Nyangoh Timoh, K., Jannin, P., \& Dou, Q. (2026). DSTED: Decoupling temporal stabilization and discriminative enhancement for surgical workflow recognition. \textit{International Journal of Computer Assisted Radiology and Surgery}, \textit{21}(6), 1397--1408. \url{https://doi.org/10.1007/s11548-026-03642-y}

% r16
\item Cheng, B., Misra, I., Schwing, A. G., Kirillov, A., \& Girdhar, R. (2022). Masked-attention mask transformer for universal image segmentation. In \textit{2022 IEEE/CVF Conference on Computer Vision and Pattern Recognition (CVPR)} (pp. 1280--1289). IEEE. \url{https://doi.org/10.1109/cvpr52688.2022.00135}

% r32
\item Deng, J., Dong, W., Socher, R., Li, L.-J., Li, K., \& Li, F.-F. (2009). ImageNet: A large-scale hierarchical image database. In \textit{2009 IEEE Conference on Computer Vision and Pattern Recognition} (pp. 248--255). IEEE. \url{https://doi.org/10.1109/cvpr.2009.5206848}

% r30
\item Dietterich, T. G., Lathrop, R. H., \& Lozano-P\'{e}rez, T. (1997). Solving the multiple instance problem with axis-parallel rectangles. \textit{Artificial Intelligence}, \textit{89}(1--2), 31--71. \url{https://doi.org/10.1016/s0004-3702(96)00034-3}

% r02
\item Gui, S., \& Wang, Z. (2024). Tail-enhanced representation learning for surgical triplet recognition. In M. G. Linguraru, Q. Dou, A. Feragen, S. Giannarou, B. Glocker, K. Lekadir, \& J. A. Schnabel (Eds.), \textit{Medical Image Computing and Computer Assisted Intervention -- MICCAI 2024} (Vol. 15011, pp. 689--699). Springer. \url{https://doi.org/10.1007/978-3-031-72120-5_64}

% r09
\item He, K., Gkioxari, G., Doll\'{a}r, P., \& Girshick, R. (2017). Mask R-CNN. In \textit{2017 IEEE International Conference on Computer Vision (ICCV)} (pp. 2980--2988). IEEE. \url{https://doi.org/10.1109/iccv.2017.322}

% r25
\item He, K., Zhang, X., Ren, S., \& Sun, J. (2016). Deep residual learning for image recognition. In \textit{2016 IEEE Conference on Computer Vision and Pattern Recognition (CVPR)} (pp. 770--778). IEEE. \url{https://doi.org/10.1109/cvpr.2016.90}

% r34
\item He, T., Zhang, Z., Zhang, H., Zhang, Z., Xie, J., \& Li, M. (2019). Bag of tricks for image classification with convolutional networks. In \textit{2019 IEEE/CVF Conference on Computer Vision and Pattern Recognition (CVPR)} (pp. 558--567). IEEE. \url{https://doi.org/10.1109/cvpr.2019.00065}

% r35
\item Jouppi, N. P., Yoon, D. H., Kurian, G., Li, S., Patil, N., Laudon, J., Young, C., \& Patterson, D. (2020). A domain-specific supercomputer for training deep neural networks. \textit{Communications of the ACM}, \textit{63}(7), 67--78. \url{https://doi.org/10.1145/3360307}

% r28
\item Kirillov, A., Wu, Y., He, K., \& Girshick, R. (2020). PointRend: Image segmentation as rendering. In \textit{2020 IEEE/CVF Conference on Computer Vision and Pattern Recognition (CVPR)} (pp. 9796--9805). IEEE. \url{https://doi.org/10.1109/cvpr42600.2020.00982}

% r26
\item Kuhn, H. W. (1955). The Hungarian method for the assignment problem. \textit{Naval Research Logistics Quarterly}, \textit{2}(1--2), 83--97. \url{https://doi.org/10.1002/nav.3800020109}

% r12
\item Li, F., Zou, S., Si, W., Gao, Y., Li, S., \& Hao, A. (2026). TRCoRSurg: Temporal-relational co-reasoning for surgical video triplet recognition. In \textit{Proceedings of the IEEE/CVF Conference on Computer Vision and Pattern Recognition (CVPR)} (pp. 2811--2820). IEEE. \url{https://openaccess.thecvf.com/content/CVPR2026/papers/Li_TRCoRSurg_Temporal-Relational_Co-Reasoning_for_Surgical_Video_Triplet_Recognition_CVPR_2026_paper.pdf}

% r08
\item Lin, T.-Y., Maire, M., Belongie, S., Hays, J., Perona, P., Ramanan, D., Doll\'{a}r, P., \& Zitnick, C. L. (2014). Microsoft COCO: Common objects in context. In D. Fleet, T. Pajdla, B. Schiele, \& T. Tuytelaars (Eds.), \textit{Computer Vision -- ECCV 2014} (Vol. 8693, pp. 740--755). Springer. \url{https://doi.org/10.1007/978-3-319-10602-1_48}

% r14
\item Lin, W., Hu, Y., Fu, H., Yang, M., Chng, C.-B., Kawasaki, R., Chui, C., \& Liu, J. (2024). Instrument-tissue interaction detection framework for surgical video understanding. \textit{IEEE Transactions on Medical Imaging}, \textit{43}(8), 2803--2813. \url{https://doi.org/10.1109/tmi.2024.3381209}

% r33
\item Loshchilov, I., \& Hutter, F. (2019). Decoupled weight decay regularization. In \textit{7th International Conference on Learning Representations (ICLR)}. OpenReview. \url{https://openreview.net/forum?id=Bkg6RiCqY7}

% r23
\item Maier-Hein, L., Reinke, A., Godau, P., Tizabi, M. D., Buettner, F., Christodoulou, E., Glocker, B., Isensee, F., Kleesiek, J., Kozubek, M., Reyes, M., Riegler, M. A., Wiesenfarth, M., Kavur, A. E., Sudre, C. H., Baumgartner, M., Eisenmann, M., Heckmann-N\"{o}tzel, D., R\"{a}dsch, T., \ldots{} J\"{a}ger, P. F. (2024). Metrics reloaded: Recommendations for image analysis validation. \textit{Nature Methods}, \textit{21}(2), 195--212. \url{https://doi.org/10.1038/s41592-023-02151-z}

% r29
\item Milletari, F., Navab, N., \& Ahmadi, S.-A. (2016). V-Net: Fully convolutional neural networks for volumetric medical image segmentation. In \textit{2016 Fourth International Conference on 3D Vision (3DV)} (pp. 565--571). IEEE. \url{https://doi.org/10.1109/3dv.2016.79}

% r06
\item Nwoye, C. I., Alapatt, D., Yu, T., Vardazaryan, A., Xia, F., Zhao, Z., Xia, T., Jia, F., Yang, Y., Wang, H., Yu, D., Zheng, G., Duan, X., Getty, N., Sanchez-Matilla, R., Robu, M., Zhang, L., Chen, H., Wang, J., \ldots{} Padoy, N. (2023). CholecTriplet2021: A benchmark challenge for surgical action triplet recognition. \textit{Medical Image Analysis}, \textit{86}, Article 102803. \url{https://doi.org/10.1016/j.media.2023.102803}

% r13
\item Nwoye, C. I., Gonzalez, C., Yu, T., Mascagni, P., Mutter, D., Marescaux, J., \& Padoy, N. (2020). Recognition of instrument-tissue interactions in endoscopic videos via action triplets. In A. L. Martel, P. Abolmaesumi, D. Stoyanov, D. Mateus, M. A. Zuluaga, S. K. Zhou, D. Racoceanu, \& L. Joskowicz (Eds.), \textit{Medical Image Computing and Computer Assisted Intervention -- MICCAI 2020} (Vol. 12263, pp. 364--374). Springer. \url{https://doi.org/10.1007/978-3-030-59716-0_35}

% r01
\item Nwoye, C. I., Yu, T., Gonzalez, C., Seeliger, B., Mascagni, P., Mutter, D., Marescaux, J., \& Padoy, N. (2022). Rendezvous: Attention mechanisms for the recognition of surgical action triplets in endoscopic videos. \textit{Medical Image Analysis}, \textit{78}, Article 102433. \url{https://doi.org/10.1016/j.media.2022.102433}

% r03
\item Nwoye, C. I., Yu, T., Sharma, S., Murali, A., Alapatt, D., Vardazaryan, A., Yuan, K., Hajek, J., Reiter, W., Yamlahi, A., Smidt, F.-H., Zou, X., Zheng, G., Oliveira, B., Torres, H. R., Kondo, S., Kasai, S., Holm, F., \"{O}zsoy, E., \ldots{} Padoy, N. (2023). CholecTriplet2022: Show me a tool and tell me the triplet---An endoscopic vision challenge for surgical action triplet detection. \textit{Medical Image Analysis}, \textit{89}, Article 102888. \url{https://doi.org/10.1016/j.media.2023.102888}

% r37
\item Padilla, R., Passos, W. L., Dias, T. L. B., Netto, S. L., \& da Silva, E. A. B. (2021). A comparative analysis of object detection metrics with a companion open-source toolkit. \textit{Electronics}, \textit{10}(3), Article 279. \url{https://doi.org/10.3390/electronics10030279}

% r17
\item Pei, J., Zhang, J., Qin, G., Wang, K., Jin, Y., \& Heng, P.-A. (2025). Instrument-tissue-guided surgical action triplet detection via textual-temporal trail exploration. \textit{IEEE Transactions on Medical Imaging}, \textit{44}(12), 5278--5289. \url{https://doi.org/10.1109/tmi.2025.3590457}

% r22
\item Pham, A. T., Raich, R., \& Fern, X. Z. (2017). Dynamic programming for instance annotation in multi-instance multi-label learning. \textit{IEEE Transactions on Pattern Analysis and Machine Intelligence}, \textit{39}(12), 2381--2394. \url{https://doi.org/10.1109/tpami.2017.2647944}

% data_cholec50
\item \textnormal{[dataset]} Research Group CAMMA. (2023). \textit{CholecT50} [Data set]. \url{https://github.com/CAMMA-public/cholect50}

% r38
\item Rueckert, T., Rauber, D., Maerkl, R., Klausmann, L., Yildiran, S. R., Gutbrod, M., Nunes, D. W., Moreno, A. F., Luengo, I., Stoyanov, D., Toussaint, N., Cho, E., Kim, H. B., Choo, O. S., Kim, K. Y., Kim, S. T., Arantes, G., Song, K., Zhu, J., \ldots{} Palm, C. (2026). Comparative validation of surgical phase recognition, instrument keypoint estimation, and instrument instance segmentation in endoscopy: Results of the PhaKIR 2024 challenge. \textit{Medical Image Analysis}, \textit{109}, Article 103945. \url{https://doi.org/10.1016/j.media.2026.103945}

% r19
\item Sharma, S., Nwoye, C. I., Mutter, D., \& Padoy, N. (2023). Surgical action triplet detection by mixed supervised learning of instrument-tissue interactions. In H. Greenspan, A. Madabhushi, P. Mousavi, S. Salcudean, J. Duncan, T. Syeda-Mahmood, \& R. Taylor (Eds.), \textit{Medical Image Computing and Computer Assisted Intervention -- MICCAI 2023} (Vol. 14228, pp. 505--514). Springer. \url{https://doi.org/10.1007/978-3-031-43996-4_48}

% r04
\item Shin, J., Cho, E., Kim, K. Y., Kim, J. Y., Kim, S. T., \& Oh, N. (2026). Towards holistic surgical scene graph. In J. C. Gee, D. C. Alexander, J. Hong, J. E. Iglesias, C. H. Sudre, A. Venkataraman, P. Golland, J. H. Kim, \& J. Park (Eds.), \textit{Medical Image Computing and Computer Assisted Intervention -- MICCAI 2025} (Vol. 15968, pp. 617--626). Springer. \url{https://doi.org/10.1007/978-3-032-05114-1_59}

% r24
\item Tejani, A. S., Klontzas, M. E., Gatti, A. A., Mongan, J. T., Moy, L., Park, S. H., Kahn, C. E., Jr., \& CLAIM 2024 Update Panel. (2024). Checklist for artificial intelligence in medical imaging (CLAIM): 2024 update. \textit{Radiology: Artificial Intelligence}, \textit{6}(4), Article e240300. \url{https://doi.org/10.1148/ryai.240300}

% r31
\item Viola, P., Platt, J. C., \& Zhang, C. (2005). Multiple instance boosting for object detection. In Y. Weiss, B. Sch\"{o}lkopf, \& J. C. Platt (Eds.), \textit{Advances in neural information processing systems} (Vol. 18, pp. 1417--1424). MIT Press. \url{https://papers.neurips.cc/paper_files/paper/2005/file/56c82ccd658e09e829f16bb99457bcbc-Paper.pdf}

% r41
\item Wagner, M., M\"{u}ller-Stich, B.-P., Kisilenko, A., Tran, D., Heger, P., M\"{u}ndermann, L., Lubotsky, D. M., M\"{u}ller, B., Davitashvili, T., Capek, M., Reinke, A., Reid, C., Yu, T., Vardazaryan, A., Nwoye, C. I., Padoy, N., Liu, X., Lee, E.-J., Disch, C., \ldots{} Bodenstedt, S. (2023). Comparative validation of machine learning algorithms for surgical workflow and skill analysis with the HeiChole benchmark. \textit{Medical Image Analysis}, \textit{86}, Article 102770. \url{https://doi.org/10.1016/j.media.2023.102770}

\balance
% r40
\item Wang, P., Cai, Z., Yang, H., Swaminathan, G., Vasconcelos, N., Schiele, B., \& Soatto, S. (2022). Omni-DETR: Omni-supervised object detection with transformers. In \textit{2022 IEEE/CVF Conference on Computer Vision and Pattern Recognition (CVPR)} (pp. 9357--9366). IEEE. \url{https://doi.org/10.1109/cvpr52688.2022.00915}

% r36
\item Wang, X., Kong, T., Shen, C., Jiang, Y., \& Li, L. (2020). SOLO: Segmenting objects by locations. In A. Vedaldi, H. Bischof, T. Brox, \& J.-M. Frahm (Eds.), \textit{Computer Vision -- ECCV 2020} (Vol. 12363, pp. 649--665). Springer. \url{https://doi.org/10.1007/978-3-030-58523-5_38}

% r21
\item Zhou, Z.-H., Zhang, M.-L., Huang, S.-J., \& Li, Y.-F. (2012). Multi-instance multi-label learning. \textit{Artificial Intelligence}, \textit{176}(1), 2291--2320. \url{https://doi.org/10.1016/j.artint.2011.10.002}

% r20
\item Zhu, X., Su, W., Lu, L., Li, B., Wang, X., \& Dai, J. (2021). Deformable DETR: Deformable transformers for end-to-end object detection. In \textit{9th International Conference on Learning Representations (ICLR)}. OpenReview. \url{https://openreview.net/forum?id=gZ9hCDWe6ke}

% r11
\item Zou, X., Yu, D., \& Zheng, G. (2025). Capturing action triplet correlations for accurate surgical activity recognition. \textit{Computerized Medical Imaging and Graphics}, \textit{124}, Article 102604. \url{https://doi.org/10.1016/j.compmedimag.2025.102604}

\end{list}
\endgroup

\end{document}